\pdfoutput=1
\documentclass[letterpaper]{article}
\usepackage[preprint]{aaai2027}
\usepackage[hyphens]{url}
\usepackage{graphicx}
\usepackage{natbib}
\usepackage{caption}
\usepackage{amsmath,amssymb}
\usepackage{booktabs}
\usepackage{multirow}

\title{OmniTree: Overcoming Cross-Motion Optimization Conflicts in\\
Humanoid Motion Tracking via Conflict-Driven Expert Tree}

\author{
    Ziming Wang\textsuperscript{\rm 1,\rm 2,\rm 3}\thanks{Work done during Ziming Wang's internship at D-Robotics.},
    Wei Sui\textsuperscript{\rm 3}\thanks{Project leaders.},
    Chuanchen Luo\textsuperscript{\rm 4},
    Yuxi Liu\textsuperscript{\rm 3},
    Lijun Han\textsuperscript{\rm 3},
    Shixiang Tang\textsuperscript{\rm 5},\\
    Yonghao He\textsuperscript{\rm 6},
    Muyi Sun\textsuperscript{\rm 1},
    Siye Wang\textsuperscript{\rm 1},
    Huiyuan Fu\textsuperscript{\rm 1},
    Man Zhang\textsuperscript{\rm 1}\corresponding,
    Junran Peng\textsuperscript{\rm 7,\rm 8}\footnotemark[2]
}
\affiliations{
    \textsuperscript{\rm 1}Beijing University of Posts and Telecommunications\\
    \textsuperscript{\rm 2}Zhongguancun Academy\\
    \textsuperscript{\rm 3}D-Robotics\\
    \textsuperscript{\rm 4}Shandong University\\
    \textsuperscript{\rm 5}University of Oxford\\
    \textsuperscript{\rm 6}Intime AI\\
    \textsuperscript{\rm 7}University of Science and Technology Beijing\\
    \textsuperscript{\rm 8}Shunde Innovation School, University of Science and Technology Beijing
}

\begin{document}

\maketitle
\thispagestyle{plain}

\begin{abstract}
General-purpose humanoid robots require motion-tracking policies capable of executing a broad repertoire of whole-body behaviors. However, jointly training a single policy on heterogeneous motions often leads to compromise solutions, where compatible motions are learned effectively while motions with conflicting optimization demands remain underfit. We identify this failure mode as cross-motion optimization conflict and propose OmniTree, a teacher--student framework that resolves such conflicts through a conflict-driven expert tree.
In the teacher phase, OmniTree employs a conflict probe to estimate cross-motion optimization conflicts and recursively grows an expert tree that partitions conflicting motions into optimization-compatible branches.
In the student phase, a root-to-leaf curriculum progressively transfers expert knowledge into a single deployable policy.
We validate OmniTree on the Unitree G1 humanoid through simulation on more than 20,000 general and challenging motion clips. Experimental results show that our tree-structured teacher achieves near-complete coverage of the training motion repertoire, while our unified student substantially surpasses strong baselines in success rate and tracking fidelity for both seen and unseen challenging motions. We further demonstrate real-world deployment of the unified policy, showcasing its ability to track diverse challenging whole-body motions beyond simulation.
\end{abstract}

\begin{links}
    \link{Code}{https://github.com/wangziming0527/OmniTree-Release}
\end{links}

\section{Introduction}
Humanoid robots are moving beyond routine locomotion toward highly dynamic, contact-rich, and coordinated whole-body behaviors, such as competitive sports \cite{ren2026smash,zhang2026learning}, martial arts \cite{xie2026kungfubot,han2025kungfubot2}, parkour maneuvers \cite{zhu2026hiking,zhuang2026deep}, and dancing \cite{Li_2026_CVPR}. Supporting this breadth requires policies capable of tracking a diverse repertoire of reference motions, including challenging whole-body behaviors.
\begin{figure}[t]
    \centering
    \includegraphics[width=1.0\linewidth]{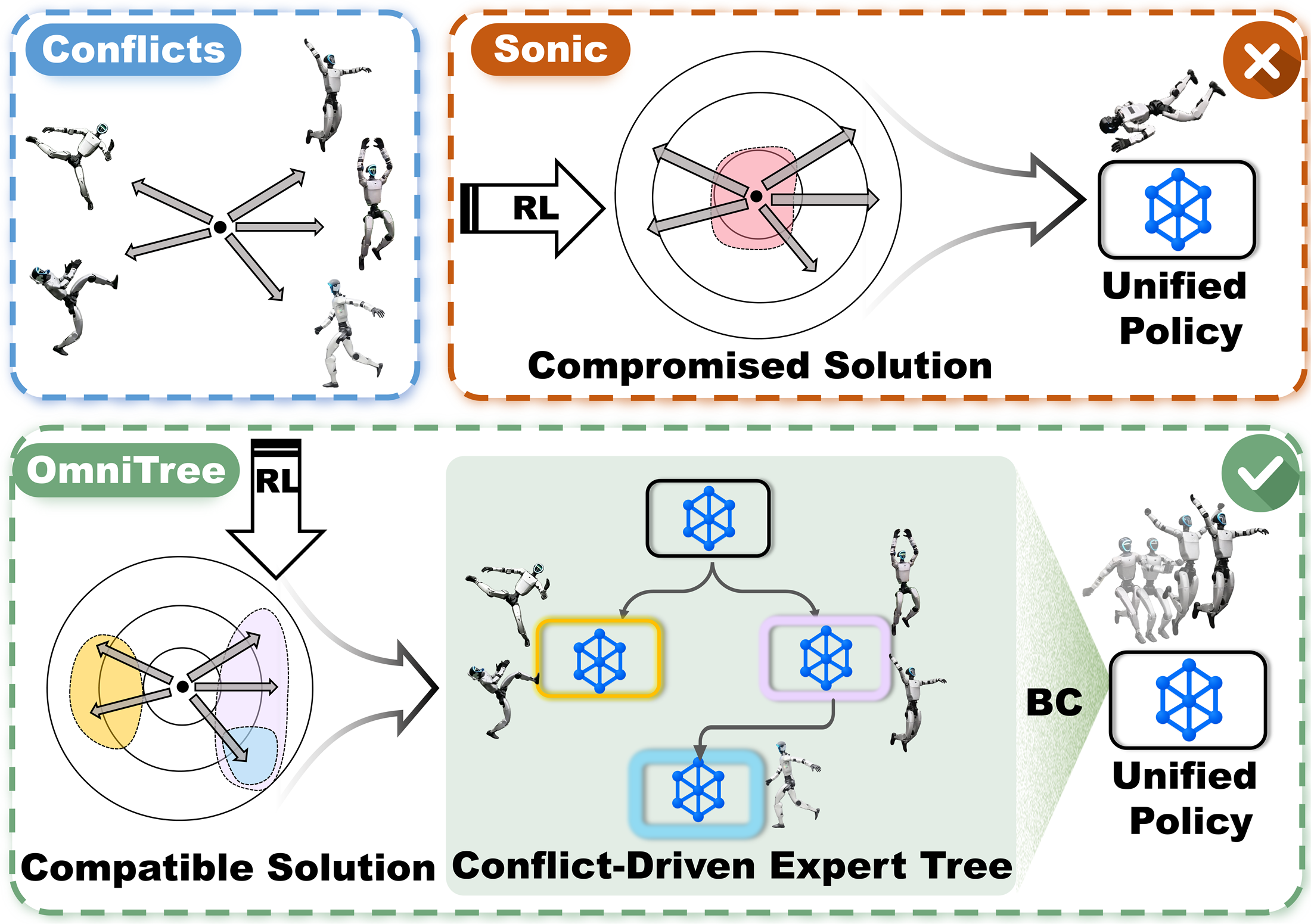}
    \caption{Cross-motion optimization conflicts lead to compromise solutions. OmniTree resolves them by constructing a Conflict-Driven Expert Tree that recursively partitions motions into optimization-compatible branches, allowing each expert to reach a compatible solution. Experts' capabilities are then distilled into a unified policy.}
    \label{teaser}
\end{figure}
Reinforcement learning (RL) offers a powerful framework for acquiring control policies through interaction with environments \cite{sutton2018reinforcement}, yet discovering whole-body behaviors from scratch remains challenging for high-degree-of-freedom humanoids \cite{he2025omnih2o}. Inefficient exploration and delicate reward engineering often produce brittle, unnatural, or suboptimal behaviors \cite{ng1999policy,peng2021learning}. To bypass this challenge, motion tracking \cite{he2025omnih2o,liao2025beyondmimic,zhang2025track,chen2025gmt} has emerged as a central paradigm for broad behavior acquisition. By leveraging retargeted human motion datasets \cite{mahmood2019amass,mao2025universal,peng2025rolemotion} and synthesized human motions \cite{huang2024stablemofusion,huang2025sigchat} as dense reference trajectories, motion-tracking methods guide RL policies toward realistic behaviors while satisfying physical constraints in simulation.

However, simply enlarging the motion repertoire does not guarantee that a single policy can effectively track increasingly diverse motions. As illustrated in Figure~\ref{teaser}, when heterogeneous motion objectives are jointly optimized under shared parameters, different motions may induce incompatible policy updates. We refer to this phenomenon as cross-motion optimization conflict, where competing updates drive the policy toward compromise solutions and leave some motions underfit despite being individually learnable.
Scaling model size \cite{luo2025sonic,qi2026humanoid} or adopting MoE architectures \cite{chen2025gmt,chen2026holomotion} can improve representation capacity and introduce expert specialization, but neither effectively resolves cross-motion optimization conflicts, which remain a fundamental bottleneck limiting unified motion tracking performance.

Our first insight is that resolving cross-motion conflicts requires identifying incompatible optimization relationships and partitioning motions accordingly, rather than merely increasing model capacity or architectural complexity. By estimating motion-wise conflicts, motions can be partitioned into optimization-compatible groups, allowing each expert to converge toward a compatible solution instead of competing within a shared policy.
However, a one-shot partition is insufficient because the compatible groups may still contain residual conflicts. As major conflicts are alleviated, these residual conflicts become the primary bottleneck limiting further optimization. This motivates our second insight: conflict resolution should be recursive, progressively refining motion partitioning to resolve residual conflicts.

Motivated by these insights, we propose OmniTree, a conflict-driven teacher--student framework that recursively grows an expert tree to partition motions by optimization compatibility. During teacher construction, OmniTree employs a few-step probe to estimate cross-motion conflicts and builds a conflict graph that captures pairwise optimization incompatibility. This graph guides recursive partitioning of conflicting motions into compatible expert branches. The resulting expert hierarchy is then distilled into a single deployable policy through a root-to-leaf curriculum. We evaluate OmniTree on the Unitree G1 humanoid with over 20,000 general and challenging motion clips. OmniTree achieves near-complete teacher coverage and substantially improves unified policy performance on both seen and unseen challenging motions.

Our contributions are threefold:
\begin{itemize}
\item We identify cross-motion optimization conflict as a key bottleneck in humanoid motion tracking and introduce a low-budget probe to estimate optimization conflicts.
\item We propose OmniTree, a teacher--student framework that recursively grows a conflict-driven expert tree to resolve cross-motion optimization conflicts and transfers expert knowledge into a unified policy through root-to-leaf curriculum distillation.
\item We evaluate OmniTree on the Unitree G1 humanoid with over 20,000 motion clips, demonstrating substantial improvements over strong baselines in tracking diverse and challenging motions.
\end{itemize}

\section{Related Work}

\subsection{Humanoid Motion Tracking}

Recent advances in humanoid motion tracking have enabled unified controllers capable of reproducing diverse whole-body behaviors from large-scale motion datasets \cite{han2025kungfubot2, luo2025sonic}. 
GMT \cite{chen2025gmt} improves motion coverage through adaptive sampling and motion mixture-of-experts, while Sonic \cite{luo2025sonic} and HoloMotion \cite{chen2026holomotion} explore larger motion corpora and more expressive architectures. 
Other specialist-to-generalist approaches \cite{wang2026experts,wang2026omnixtreme,qi2026humanoid} first train multiple motion experts and then consolidate their knowledge into a unified policy.
However, existing expert-based approaches typically partition motions according to kinematic representations or learned routing features, which capture behavioral similarity rather than optimization compatibility. Moreover, their flat expert structures cannot recursively identify and resolve residual conflicts after specialization, leaving hard motion subsets underfit despite being individually learnable. OmniTree instead constructs experts based on measured cross-motion optimization conflicts and recursively grows a hierarchical expert tree, adaptively resolving residual conflicts to obtain high-quality experts for unified policy learning.

\subsection{Multi-Task Learning and Optimization Conflict}

Optimization conflict has been extensively studied in multi-task learning, where jointly optimized objectives may interfere through conflicting updates. 
Gradient-based methods such as PCGrad \cite{yu2020pcgrad} and CAGrad \cite{liu2021cagrad} alleviate interference by modifying optimization directions, while TAG \cite{fifty2021efficiently} introduces task affinity estimation through loss perturbations for task grouping.
However, humanoid motion tracking introduces additional challenges due to the high-dimensional, noisy, and non-stationary nature of on-policy RL optimization. Instantaneous gradients may reflect transient optimization noise rather than stable motion-level conflicts, while single-step loss perturbations can be dominated by rollout variance and fail to capture reliable optimization interactions. 
OmniTree addresses this gap by introducing a few-step adaptation probe that measures accumulated motion-wise loss responses after controlled optimization, providing a more reliable signal for resolving optimization conflicts under humanoid motion tracking.

\section{Cross-Motion Optimization Conflict}

Joint training on heterogeneous motions can produce compromised solutions even when individual motions are learnable. 
To characterize this phenomenon, we analyze cross-motion optimization conflicts from three perspectives: whether joint optimization causes degradation, whether motion partitioning matters, and how conflicts emerge during optimization.

\subsubsection{Joint Optimization Leads to Underfit Motions}
\begin{figure}[t]
    \centering
    \includegraphics[width=1.0\linewidth]{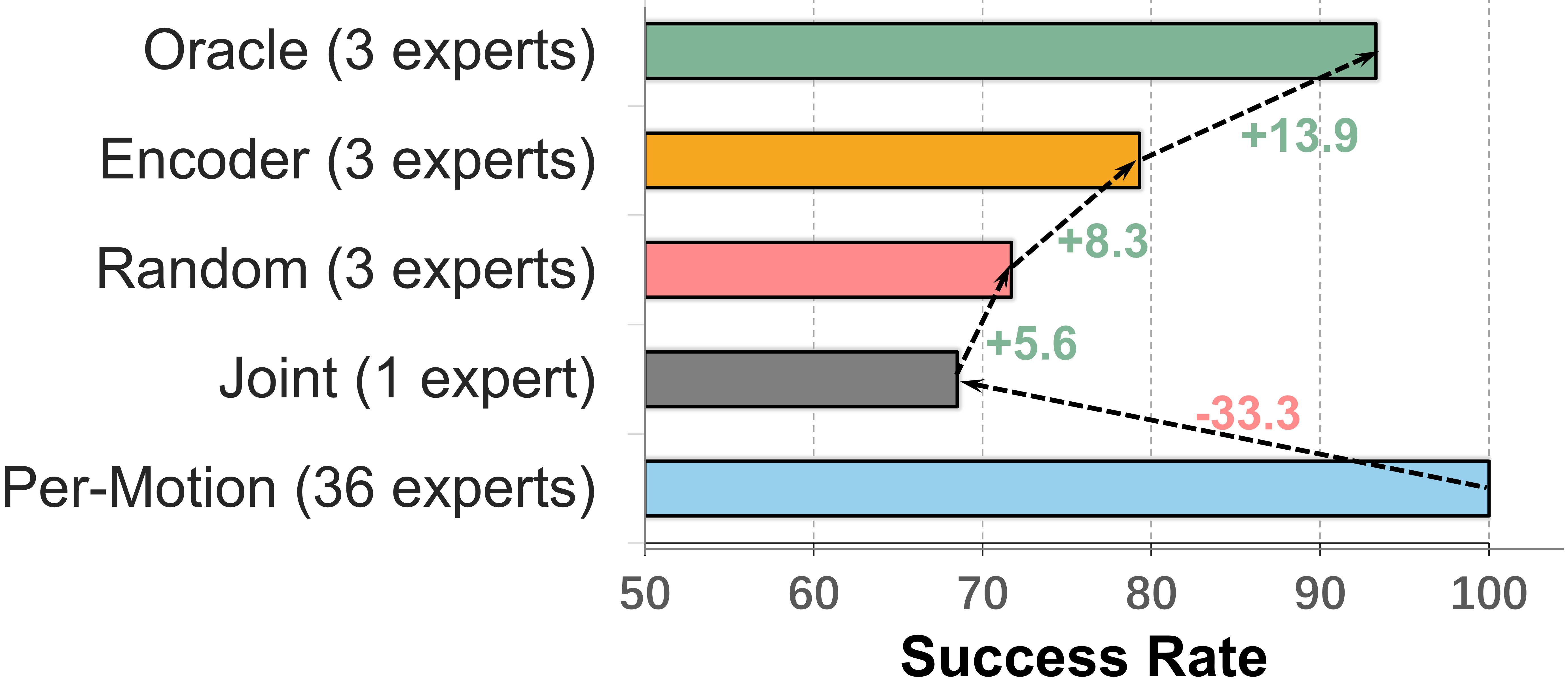}
    \caption{Pilot study on motion partitioning. Joint training results in low success rate, while oracle partitioning approaches per-motion performance with only 3 experts, suggesting that joint optimization hinders tracking performance and proper partitioning is crucial for alleviating such degradation.}
    \label{pilot_1}
\end{figure}

We compare per-motion and joint training on 36 randomly selected challenging motions with matched capacity and training budget for each setting.
As shown in Figure~\ref{pilot_1}, individual policies achieve 100\% success rate, while a unified policy trained on all motions performs substantially worse.
This indicates that the degradation arises not only from motion difficulty, but also from conflicts among jointly optimized motions.
However, training a separate per-motion policy does not scale to large repertoires: extending individual training to over 20,000 clips is estimated to exceed 100k GPU-hours, motivating a principled grouping strategy.

\subsubsection{Motion Partitioning Matters}
We further examine whether introducing a small number of experts can alleviate this limitation and whether motion partitioning matters. Under the same model capacity and training budget, we compare different partitions using only three experts. While random and encoder-based partitioning provide limited improvements, oracle partitioning substantially improves performance and approaches the result of 36 individually trained policies.
This observation suggests that the benefit of partitioning does not simply come from increasing the number of experts. Instead, how motions are partitioned plays an important role in resolving cross-motion conflicts, motivating the need for a principled approach to partition motions.

\subsubsection{Understanding Optimization Conflict}
\begin{figure}[t]
    \centering
    \includegraphics[width=1.0\linewidth]{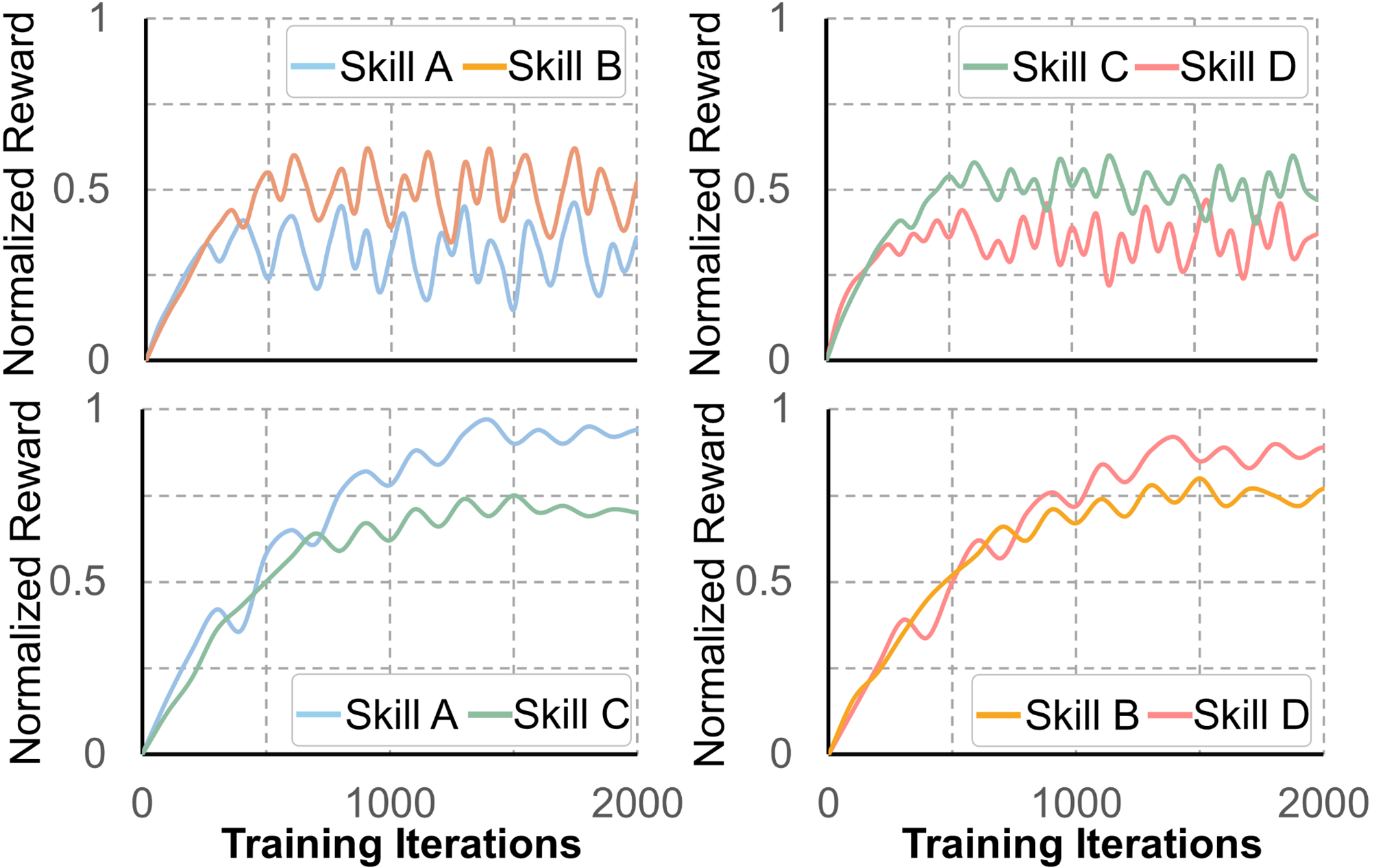}
    \caption{Reward dynamics of cross-motion optimization conflicts (Skills A--D denote flip, backflip, sprint, and jump). Conflicting pairs (top row) exhibit competing reward trends, whereas compatible pairs (bottom row) improve jointly regardless of motion similarity.}
    \label{pilot_2}
\end{figure}

To understand why encoder-based partitioning remains inferior to oracle partitioning, we analyze the optimization dynamics of different motion pairs. Figure~\ref{pilot_2} tracks the reward evolution when jointly optimizing representative motion pairs.
Some motion pairs exhibit competing optimization trends, where the reward of one motion increases while the reward of another decreases, indicating that improving one motion can negatively affect another through shared parameters. In contrast, other pairs improve consistently.
Interestingly, these optimization conflicts are not explained by motion similarity: visually similar motions, such as flip (Skill A) and backflip (Skill B), may still exhibit conflicting optimization behaviors, whereas visually different motions, such as flip (Skill A) and sprint (Skill C), can be jointly optimized.
This observation suggests that motion appearance or semantic similarity alone is insufficient for determining effective motion partitioning.

\begin{figure*}[t]
    \centering
    \includegraphics[width=1.0\linewidth]{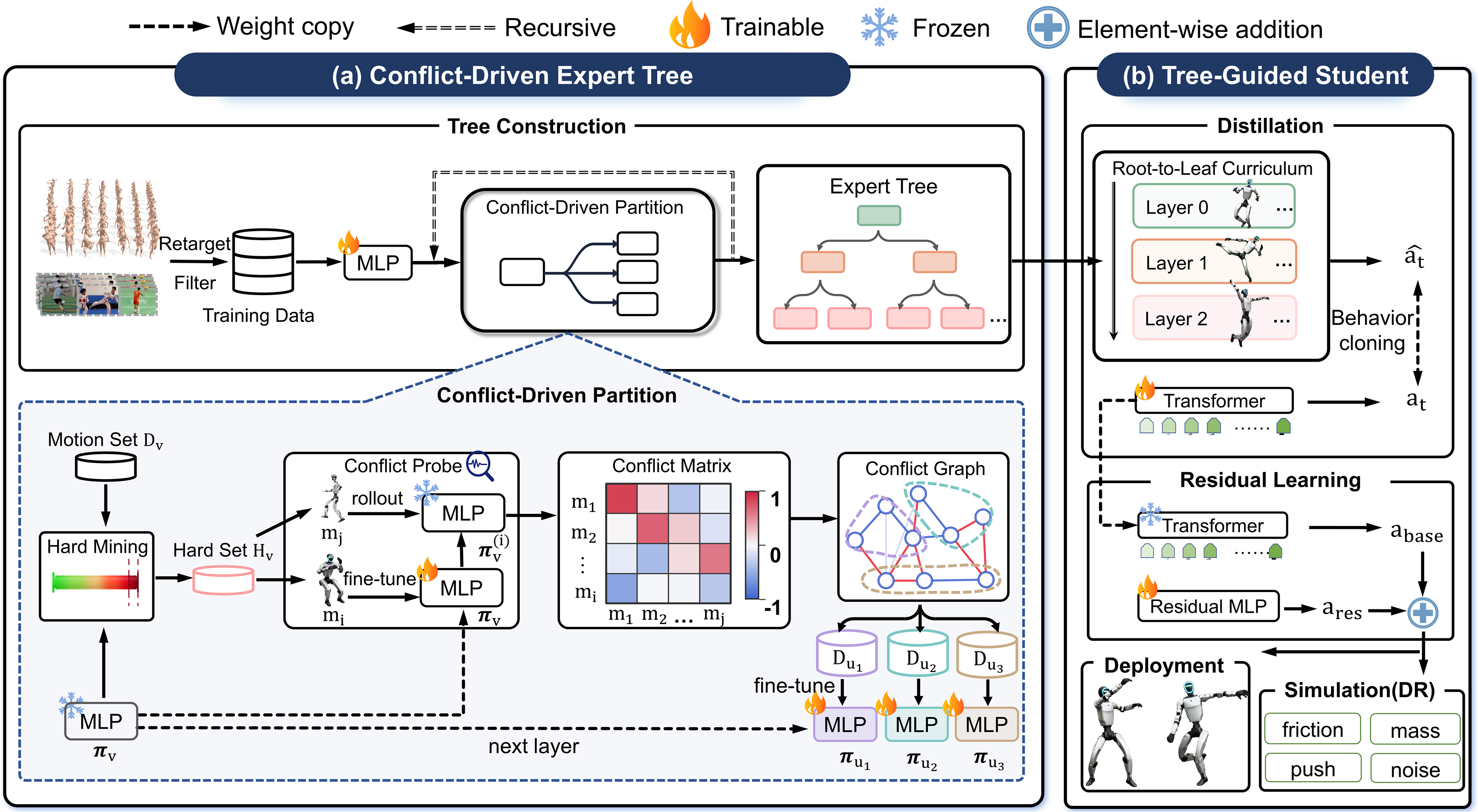}
    \caption{Overview of OmniTree. (a) During teacher construction, hard mining identifies motions that remain underfit, while a few-step conflict probe estimates cross-motion optimization conflicts and recursively partitions conflicting motions into optimization-compatible branches, forming a Conflict-Driven Expert Tree. (b) During student training, a root-to-leaf curriculum distills the tree's expert capabilities into a single deployable policy, followed by residual reinforcement learning for further refinement. All policies follow the same reference-conditioned motion tracking formulation.}
    \label{fig:pp}
\end{figure*}

\section{Methodology}

\subsection{Motion Tracking Formulation}

We formulate humanoid motion tracking as a reinforcement learning
problem, where a policy $\pi_\theta$ maps the robot state
$\mathbf{s}_t$ and motion-specific tracking goal $\mathbf{g}^{i}_t$
to joint actions. The policy is optimized for each motion $m_i$ with
PPO \cite{schulman2017proximal} under its tracking objective:

\begin{equation}
J_i(\theta)
=
\mathbb{E}_{\tau\sim\pi_\theta,m_i}
\left[
\sum_t \gamma^t r_i(\mathbf{s}_t,\mathbf{a}_t)
\right],
\end{equation}
where $\tau$ denotes the sampled trajectory, $\gamma$ is the discount
factor, and $r_i$ is the motion-specific tracking reward. Detailed
environment settings, observations, reward terms, and PPO training
configurations are provided in Appendix~\ref{app:implementation}.

\subsection{Conflict-Driven Expert Tree}
As illustrated in Figure~\ref{fig:pp}, OmniTree recursively grows experts through conflict-driven partitioning.
Each tree node $v$ consists of an expert policy $\pi_v$ parameterized by
$\theta_v$ and an associated motion subset $\mathcal{D}_v$.
The root node is initialized with the complete training set
$\mathcal{D}_0=\mathcal{D}$. After optimizing $\pi_v$ on $\mathcal{D}_v$,
motions that remain underfit are collected into a hard subset
$\mathcal{H}_v$, which is recursively partitioned according to their
cross-motion conflicts.

\subsubsection{Few-Step Conflict Probe}

The goal of the conflict probe is to estimate whether two motions induce optimization conflicts. 
For each source motion $m_i\in\mathcal{H}_v$, we perform a few-step PPO
adaptation from the current expert:

\begin{equation}
\pi_v^{(i)}
=
\mathrm{PPO}(\pi_v,m_i,B),
\end{equation}
where $\pi_v^{(i)}$ denotes the adapted policy and $B$ denotes the number of PPO update iterations used to adapt the current expert policy on $m_i$. We set $B=50$ following the analysis in Experiments; hard-mining scope and probing hyperparameters are detailed in Appendices~\ref{app:tree_scope} and~\ref{app:probe_hparams_section}.

Let $\mathcal{L}_j(\pi)$ denote the PPO actor surrogate loss of motion $m_j$
under policy $\pi$. We then compute the loss for $\pi_v$ and $\pi_v^{(i)}$ on the same rollout buffer induced by $\pi_v^{(i)}$ to reduce rollout variance. The pairwise optimization response is:
\begin{equation}
M_{ij}
=
\mathcal{L}_j(\pi_v^{(i)})
-
\mathcal{L}_j(\pi_v).
\end{equation}
The responses form an interaction matrix $M$, where positive $M_{ij}$
indicates conflict and negative values indicate compatible optimization
effects.

\subsubsection{Conflict Graph Construction and Motion Partition}

The raw interaction matrix $M$ is directional, since optimizing one
motion may have asymmetric effects on another. We first remove
motion-specific bias through double centering:

\begin{equation}
R_{ij}
=
z_{\mathrm{off}}(M_{ij}
-
\bar{M}_{i\cdot}
-
\bar{M}_{\cdot j}
+
\bar{M}_{\cdot\cdot}),
\end{equation}
where $z_{\mathrm{off}}$ denotes the off-diagonal standardization.

To obtain an undirected optimization relation for partitioning, we
separate conflicting and cooperative interactions:

\begin{equation}
C_{ij} = \frac{[R_{ij}]_+ + [R_{ji}]_+}{2},\;
S_{ij} = \frac{[-R_{ij}]_+ + [-R_{ji}]_+}{2},
\end{equation}
where $[x]_+=\max(x,0)$ denotes the non-negative part of $x$. $C_{ij}$ measures mutual optimization conflict by aggregating positive
interactions, while $S_{ij}$ captures compatible optimization effects by
aggregating negative interactions.

Based on these relations, OmniTree constructs a conflict graph by defining the clustering affinity as:
\begin{equation}
A_{ij}=[S_{ij}-C_{ij}]_+ .
\end{equation}
This affinity preserves compatible interactions while removing conflicting
connections, and spectral clustering on $A$ yields motion clusters.
To avoid unnecessary expert proliferation, OmniTree selects the smallest
number of clusters that sufficiently separates dominant conflicts. For a partition $\mathcal{P}_K$, let $\kappa(i)$ denote the cluster
assignment of motion $m_i$. We measure:
\begin{equation}
\rho_c(K)
=
\frac{
\sum_{\kappa(i)\neq\kappa(j)}C_{ij}
}{
\sum_{i\neq j}C_{ij}
}.
\end{equation}
The selected cluster number is:
\begin{equation}
K^*
=
\min\{K|\rho_c(K)\geq\eta\},
\end{equation}
where the conflict separation threshold $\eta=0.95$ in our setting (corresponding to a 5\% remaining-conflict threshold).

\begin{table*}[t]
\centering
\small
\setlength{\tabcolsep}{5pt}
\begin{tabular}{l cccc cccc cc}
\toprule
\multirow{2}{*}{\textbf{Method}} & \multicolumn{4}{c}{\textbf{General Set}} & \multicolumn{4}{c}{\textbf{Hard Set}} & \multicolumn{2}{c}{\textbf{Unseen Hard Set}} \\
\cmidrule(lr){2-5} \cmidrule(lr){6-9} \cmidrule(lr){10-11}
 & \textbf{SR$\uparrow$} & \textbf{MPJPE$\downarrow$} & \textbf{$\Delta$ Vel$\downarrow$} & \textbf{$\Delta$ Acc$\downarrow$} & \textbf{SR$\uparrow$} & \textbf{MPJPE$\downarrow$} & \textbf{$\Delta$ Vel$\downarrow$} & \textbf{$\Delta$ Acc$\downarrow$} & \textbf{SR$\uparrow$} & \textbf{MPJPE$\downarrow$} \\
\midrule
Any2Track & 79.87 & 447.28 & 6.29 & 1.74 & 36.51 & 623.59 & 10.13 & 3.51 & 26.89 & 778.91 \\
HoloMotion & 95.12 & 295.41 & 4.18 & 1.42 & 45.87 & 592.14 & 9.42 & 3.57 & 38.25 & 735.66 \\
Sonic & 97.51 & 285.39 & 4.02 & 1.34 & 60.64 & 554.59 & 8.31 & 3.38 & 51.66 & 692.95 \\
\midrule
OmniTree-Student$\dagger$ & 98.41 & \textbf{279.83} & \textbf{3.94} & \textbf{1.19} & 81.74 & 381.19 & 8.16 & \textbf{2.68} & 78.68 & 439.47 \\
OmniTree-Student & \textbf{98.65} & 282.15 & 3.96 & 1.24 & \textbf{82.91} & \textbf{379.62} & \textbf{7.80} & 2.76 & \textbf{79.37} & \textbf{435.84} \\
\midrule
OmniTree-Teacher & 99.85 & 75.53 & 3.67 & 1.18 & 98.79 & 133.10 & 5.28 & 2.12 & -- & -- \\
\bottomrule
\end{tabular}
\caption{Performance comparison on general, hard, and unseen hard motion sets. $\dagger$ denotes the student trained with tree-guided distillation only, without residual reinforcement learning. Bold indicates the best unified policy (teacher excluded). OmniTree-Teacher achieves near-complete coverage of the training set, while OmniTree-Student distills these capabilities into a single unified policy and achieves substantial gains on challenging and unseen motions.}
\label{table1}
\end{table*}

\subsubsection{Recursive Expert Growth}

The resulting clusters are used as motion groups. For each group $G_{u_k}$,
a child expert $\pi_{u_k}$ is initialized from the parent expert
$\pi_v$ and fine-tuned on $G_{u_k}$. Hard motions are further partitioned by the same conflict estimation procedure, recursively
growing the expert tree. Child fine-tuning settings and the resulting tree topology are summarized in Appendices~\ref{app:child_training} and~\ref{app:tree_stats}.

\begin{table}[t]
\centering
\small 
\setlength{\tabcolsep}{5pt}
\begin{tabular}{l cccc}
\toprule
\textbf{Method} & \textbf{SR$\uparrow$} & \textbf{MPJPE$\downarrow$} & \textbf{$\Delta$ Vel$\downarrow$} & \textbf{$\Delta$ Acc$\downarrow$} \\
\midrule
Chain   &   75.67    &     147.63     &  6.12  &  2.58          \\
Flat    &   78.58    &     147.27  &  5.86  &  2.43    \\
Random      &  77.20     &   156.97   &  6.56  &  2.71     \\
Encoder &  83.32     &       157.21  &  5.73  &  2.35       \\
\midrule
Ours    &    \textbf{98.79}   &    \textbf{133.10}  &  \textbf{5.28}  &  \textbf{2.12}   \\
\bottomrule
\end{tabular}
\caption{Ablation of expert structure and motion partitioning strategies on
the Hard Set. The results show that both recursive expert growth
and conflict-driven motion partitioning are critical for constructing
high-quality teachers.}
\label{table2}
\end{table}

\subsection{Tree-Guided Student Learning}

\subsubsection{Root-to-Leaf Curriculum}
The expert tree provides experts for different motion groups,
while deployment requires a single unified policy. OmniTree transfers
expert capabilities into a student policy through a root-to-leaf
curriculum. The student adopts a Transformer-based architecture
\cite{vaswani2017attention}.

Instead of exposing all experts simultaneously, OmniTree follows the
hierarchy of the expert tree and progressively introduces supervision
from shallow experts to deeper experts. This curriculum enables the
student to first acquire shared motion tracking capabilities and then
gradually absorb expert capabilities from deeper layers. The distillation objective, curriculum schedule, and sampling strategy are provided in Appendix~\ref{app:student}.

\subsubsection{Residual Policy Refinement}

To improve deployment robustness, OmniTree further refines the
distilled policy with residual reinforcement learning
\cite{johannink2019residual}. The distilled policy is frozen to preserve
the acquired motion repertoire, while an additional residual policy
learns corrective actions under domain randomization:
\begin{equation}
\mathbf{a}_t
=
\pi_{\mathrm{BC}}(\mathbf{h}_t)
+
\Delta\pi_{\psi}(\mathbf{h}_t),
\end{equation}
where $\pi_{\mathrm{BC}}$ denotes the frozen student policy and
$\Delta\pi_{\psi}$ is a residual MLP trained with RL. Domain randomization ranges and residual refinement details are provided in Appendices~\ref{app:domain_randomization} and~\ref{app:student}.

\section{Experiments}
\label{sec:exp}

\subsection{Experimental Setup} 
We conduct extensive experiments to answer the following research
questions:
\begin{itemize}
\item \textbf{Q1:} How effectively does OmniTree improve unified humanoid motion
tracking across diverse and challenging motions?
\item \textbf{Q2:} How do expert topology and motion partitioning affect teacher
performance?
\item \textbf{Q3:} Why does OmniTree benefit from recursive expert tree construction?
\item \textbf{Q4:} Why is the PPO loss response used as the conflict signal?
\item \textbf{Q5:} Can the expert capabilities discovered by OmniTree be
effectively transferred into a single unified policy?
\item \textbf{Q6:} Can OmniTree be deployed for tracking challenging humanoid behaviors in real-world settings?
\end{itemize}

\subsubsection{Baselines}
We compare OmniTree with three open-source methods: \textbf{Any2Track}, an MLP-based tracking policy emphasizing perturbation robustness; \textbf{HoloMotion}, an end-to-end framework powered by a sparsely-activated Mixture-of-Experts (MoE) architecture; and \textbf{Sonic}, a versatile VQ-VAE-based behavior foundation model widely used for downstream tasks such as teleoperation.

\subsubsection{Metrics}
We evaluate policies using four metrics: success rate \textbf{SR} (\%), where an episode fails if root height deviates by more than 0.25 m or root orientation by more than 1 rad at any frame (following Sonic); global Mean Per-Joint Position Error (\textbf{MPJPE}, mm) for positional and postural accuracy; and velocity error (\textbf{$\Delta$ Vel}, mm/frame) and acceleration error (\textbf{$\Delta$ Acc}, mm/frame$^2$) for dynamic fidelity.

\subsubsection{Datasets}
We curate a training dataset of 22,287 motion clips, comprising a General
Set and a Hard Set. 
The General Set contains 18,300 clips collected from LAFAN1
\cite{harvey2020robust}, AMASS \cite{mahmood2019amass}, and Sonic
\cite{luo2025sonic}, with simple and semantically redundant motions
removed.
The Hard Set contains 3,987 challenging clips collected from AIST++
\cite{li2021ai}, the Motion-X Kungfu subset \cite{lin2023motion}, and
in-the-wild videos.
We additionally construct an Unseen Hard Set of 1,228 clips---621 held out from our hard pool and 607 from KungFuAthlete \cite{lei2026kungfuathletebot}---strictly excluded from training to evaluate both clip-level and dataset-level generalization.
Raw motions are refined using GVHMR \cite{shen2024world} and PHC
\cite{luo2023perpetual} for motion estimation and physics-based filtering, with full preprocessing and filtering details provided in Appendix~\ref{app:data_preprocessing}.
All compared methods are trained from scratch on the same training split.

\subsubsection{Implementation Details}
All policies are trained and evaluated on the Unitree G1 humanoid. For fair comparison, OmniTree is evaluated solely with its single 14.93M unified student at inference---comparable to Sonic (17.76M), Any2Track (17.17M), and HoloMotion (17.25M). The offline teacher tree comprises 4 specialization levels and 52 experts (including the root) and is discarded after distillation. Total training takes 1,180 GPU-hours (996 for teacher construction, 153 for distillation, and 31 for residual RL), below HoloMotion (1,522) and Sonic (1,259) and comparable to Any2Track (916). Our ablations show that the improvement mainly comes from conflict-driven partitioning rather than simply increasing the number of experts. Additional simulator, architecture, and hyperparameter details are provided in Appendices~\ref{app:implementation} and~\ref{app:tree_construction}, and the layer-wise teacher compute breakdown is reported in Appendix~\ref{app:computational_cost}.

\subsection{Experimental Results}

\subsubsection{End-to-End Performance (Q1)}
Table~\ref{table1} compares OmniTree against baselines across all motion sets. With only 52 offline experts across over 20,000 clips, the OmniTree teacher achieves 99.85\% and 98.79\% success rates on the General and Hard sets, confirming that underfit motions remain learnable once conflicts are separated. The unified OmniTree student outperforms all baselines across all evaluation sets, with particularly large gains on challenging and unseen motions. Compared with tree-guided distillation alone, residual reinforcement learning further improves success rate on challenging motions while preserving tracking accuracy. Qualitative comparisons on highly dynamic motions against Sonic are provided in Appendix~\ref{app:dynamic_motion}.

\begin{figure}[t]
    \centering
    \includegraphics[width=1.0\linewidth]{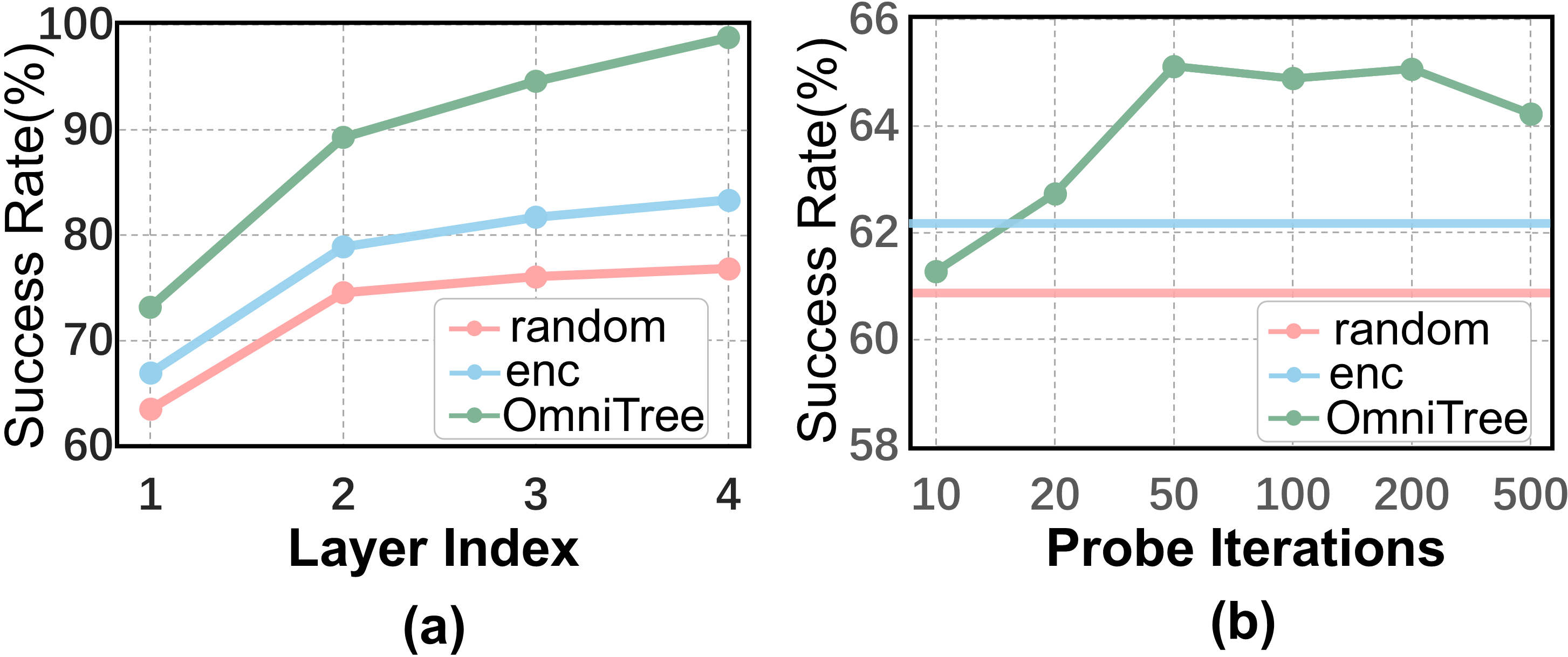}
    \caption{(a) Effect of recursive expert growth. OmniTree improves with deeper layers by resolving residual conflicts, while other methods quickly saturate.
(b) Effect of probing horizon. The horizon trades off estimation quality and adaptation range: short probes are sensitive to optimization noise, while long probes deviate from the expert.}
    \label{tree-exp-3}
\end{figure}

\subsubsection{Impact of Expert Structure and Partitioning on Teacher (Q2)}
Table~\ref{table2} investigates the impact of expert structure and partitioning on teacher performance under a matched budget of 52 experts. We first compare different tree structures: Flat separates motions only once, whereas Chain follows progressive failure-based chaining as in PHC \cite{luo2023perpetual} and cannot resolve multiple conflicting groups at the same level.
\begin{figure}[t]
    \centering
    \includegraphics[width=0.95\linewidth]{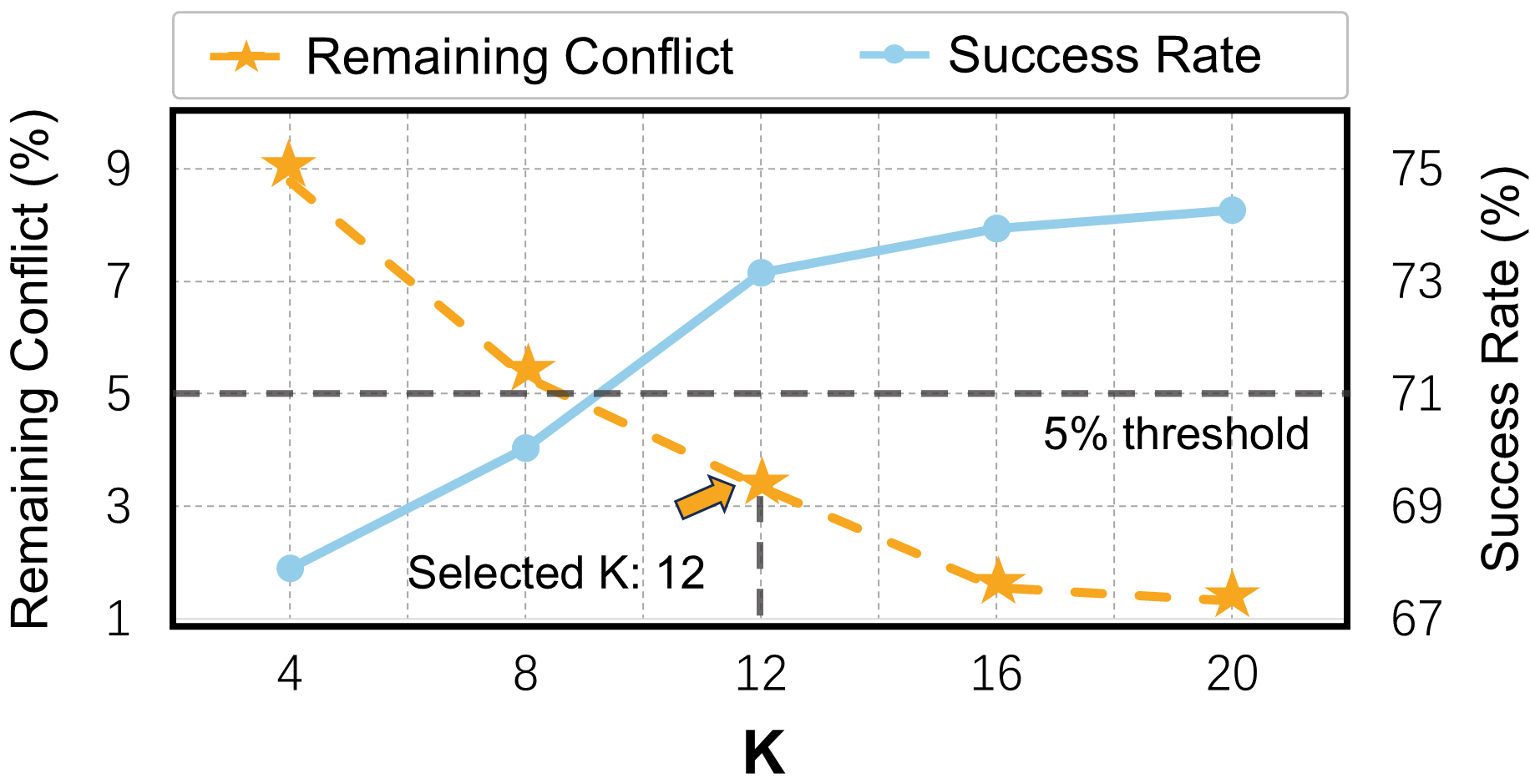}
    \caption{Effect of branching factor $K$. Increasing $K$ lowers remaining conflict and improves teacher success rate. Under the 5\% conflict threshold ($\eta=0.95$), OmniTree selects $K=12$, beyond which gains plateau.}
    \label{tree-exp-2}
\end{figure}
\begin{figure*}[t]
    \centering
    \includegraphics[width=0.95\linewidth]{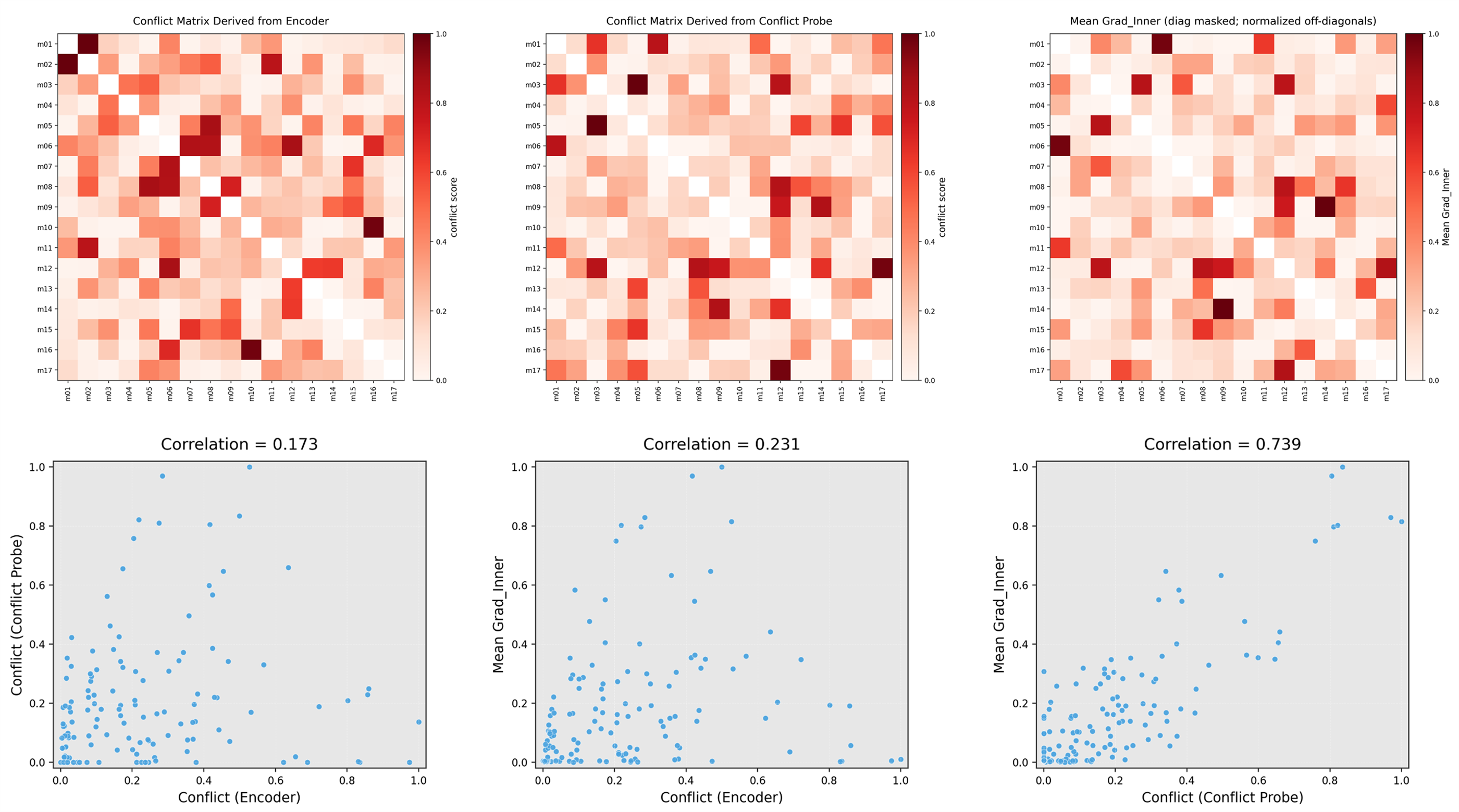}
    \caption{Comparison of pairwise motion-conflict signals across a 17-motion subset (\texttt{m01}--\texttt{m17}). Top: conflict matrices derived from motion-encoder similarity, our few-step conflict probe, and averaged gradient inner products (\texttt{Mean Grad\_Inner}, which reduces single-step gradient variance as a diagnostic optimization reference). Bottom: pairwise correlations across off-diagonal entries. Encoder similarity aligns weakly with optimization-level interactions ($0.173$, $0.231$), whereas the conflict probe is substantially more consistent with averaged gradient inner products ($0.739$).}
    \label{fig:conflict_signal}
\end{figure*}
In contrast, OmniTree's hierarchical topology enables parallel separation and recursive refinement of residual conflicts, achieving substantially stronger teacher performance; Chain, Flat, and OmniTree require 827, 751, and 996 GPU-hours, respectively.
We further compare motion partitioning strategies under the same tree structure. Random partitioning and Encoder partitioning, which clusters motion embeddings via K-Means \cite{wang2026experts}, yield limited gains, whereas conflict-driven partitioning achieves the strongest performance. This confirms that expert topology alone is insufficient: motions must be partitioned by optimization conflict rather than behavioral similarity (as further visualized in Figure~\ref{fig:conflict_signal}).

\subsubsection{Benefits of Recursive Growth (Q3)}
Figure~\ref{tree-exp-3}(a) analyzes the effect of recursive expert growth. OmniTree
continues improving as deeper experts are added, while random and
encoder-based trees quickly saturate. This indicates that a single partition is insufficient, as residual conflicts remain after initial separation. Recursive expert growth progressively resolves these conflicts and recovers previously underfit motions.
Figure~\ref{tree-exp-2} further studies the branching factor $K$. Increasing $K$ reduces the remaining conflict ratio and improves teacher performance, indicating that finer partitioning is beneficial when it isolates incompatible motions. \begin{figure}[t]
    \centering
    \includegraphics[width=0.98\linewidth]{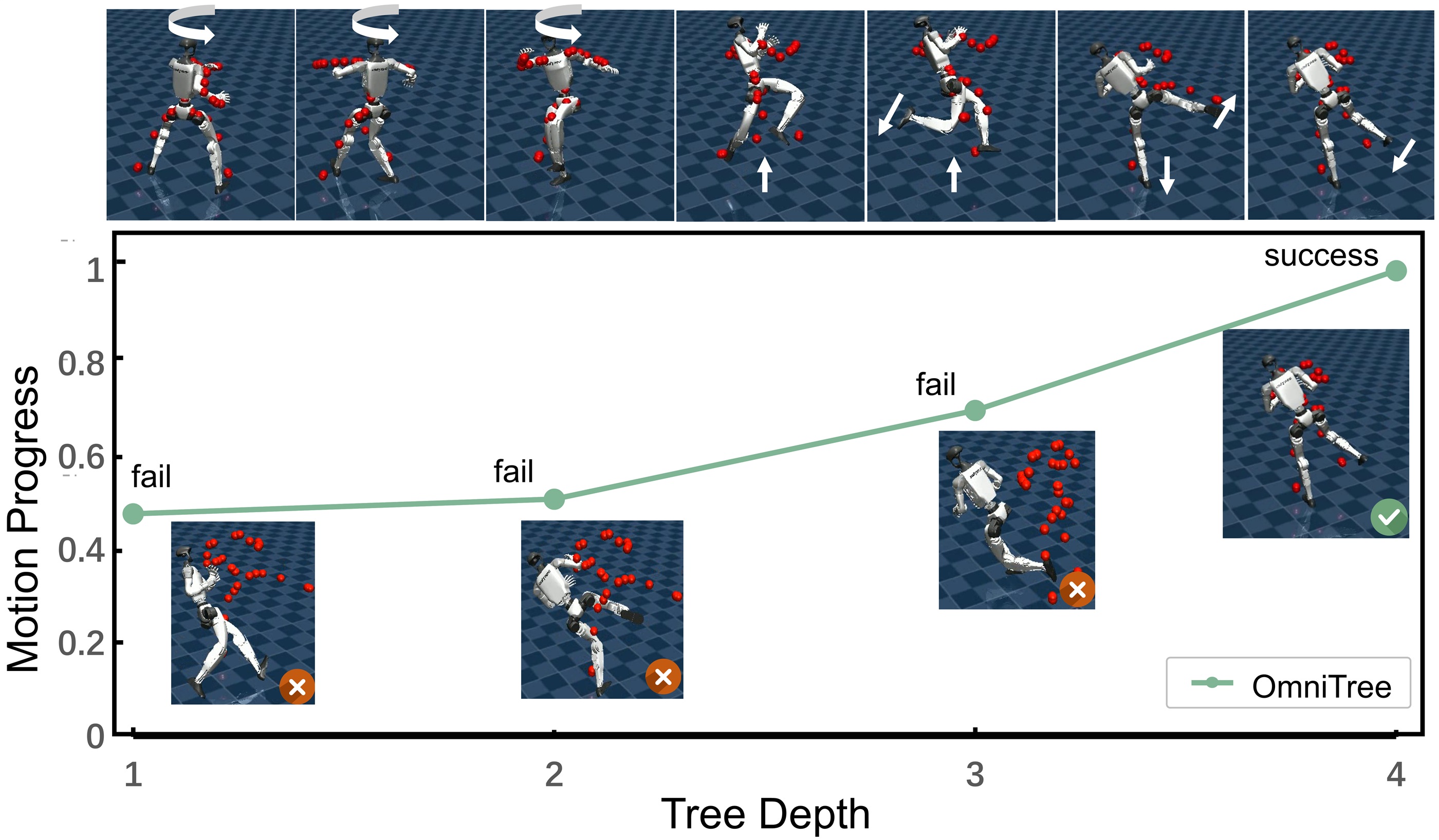}
    \caption{Qualitative progression across expert-tree depths on a highly dynamic spinning jump-kick. Recursive conflict-driven specialization progressively extends tracking completion from early falls (Depths 1--3) to fall-free full-clip execution at Depth 4.}
    \label{fig:layer_quali}
\end{figure}
Following our threshold criterion ($\eta=0.95$, i.e., 5\% remaining conflict), $K=12$ is selected as the smallest tested value below the threshold, beyond which performance saturates, showing that continuously increasing expert branches yields limited further gains. Figure~\ref{fig:layer_quali} qualitatively illustrates this recursive progression on a highly dynamic spinning jump-kick: as the motion is routed to deeper specialized experts (Tree Depth 1--4), tracking completion steadily improves from early falls to fall-free full-clip execution at depth 4.

\begin{table}[t]
\centering
\small
\begin{tabular}{lccc}
\toprule
\textbf{Signal} &
\textbf{Spearman} $\uparrow$ &
\textbf{P. Gain} $\uparrow$ &
\textbf{SR (\%)} $\uparrow$ \\
\midrule
Gradient &
0.25 &
0.22 &
64.90 \\
Tracking Metric &
0.46 &
0.45 &
67.36 \\
PPO Loss &
\textbf{0.89} &
\textbf{0.62} &
\textbf{73.15} \\
\bottomrule
\end{tabular}
\caption{Comparison of optimization interaction signals for expert partitioning. Spearman measures signal reproducibility, while Partition Gain evaluates the quality of expert decomposition. PPO-loss response achieves the most reliable conflict estimation and best partitioning performance.}
\label{table3}
\end{table}

\begin{figure*}[t]
    \centering
    \includegraphics[width=0.88\linewidth]{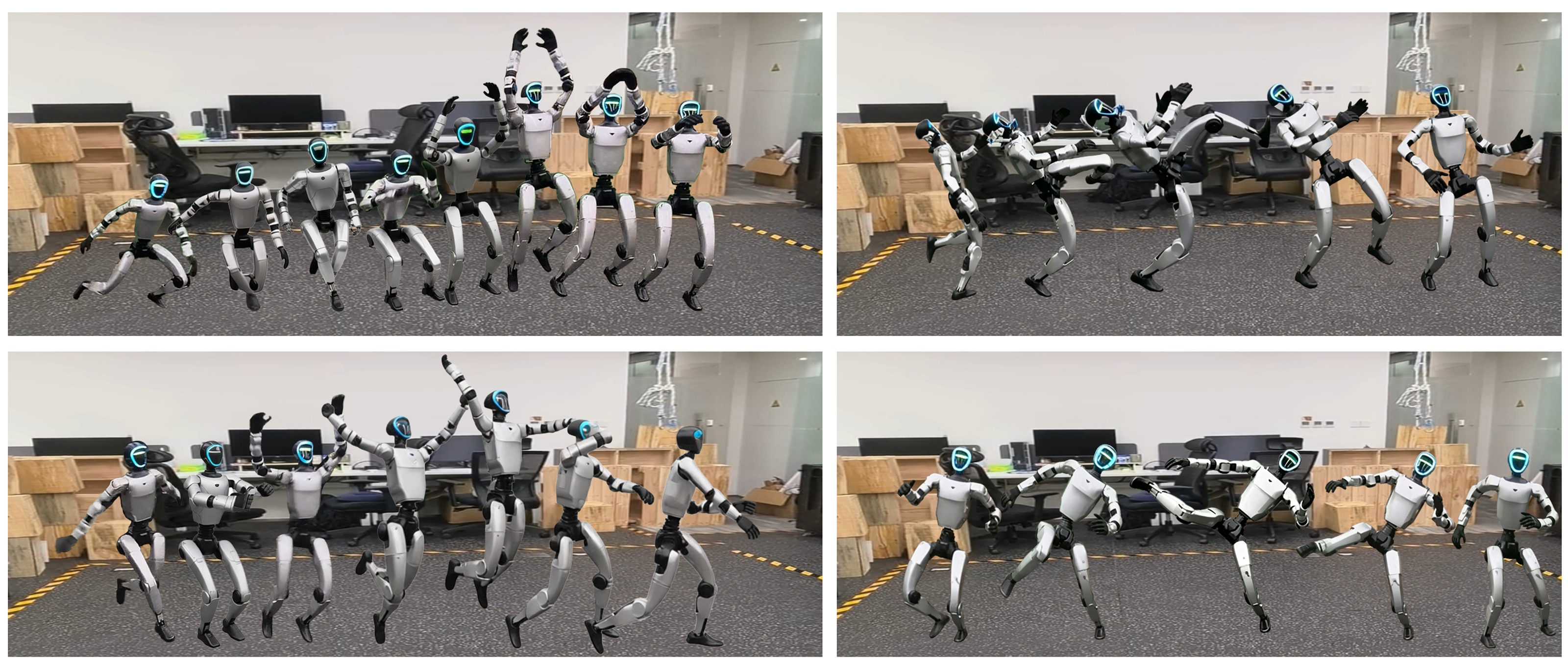}
    \caption{Real-world deployment of the unified OmniTree student on Unitree G1. The single policy executes diverse challenging whole-body behaviors, demonstrating the transfer of expert capabilities beyond simulation.}
    \label{tree-exp-5}
\end{figure*}

\subsubsection{Analysis of the Conflict Signal (Q4)}
\label{sec:conflict_signal}
OmniTree requires a reliable conflict signal because expert partitioning is repeatedly performed under different nodes and motion subsets. Table~\ref{table3} compares gradient-based, tracking-metric, and PPO-loss-response signals. Spearman correlation measures the reproducibility of discovered motion relationships (averaged pairwise across three seeds on off-diagonal double-centered scores from the same checkpoint), while Partition Gain evaluates whether a signal can produce effective expert divisions by reducing cross-motion conflicts while preserving cooperative relations. Although tracking metrics directly measure motion quality, they do not capture optimization interactions between motions, and instantaneous gradients are unstable under noisy and non-stationary on-policy RL. In contrast, PPO-loss response provides a more reproducible interaction signal and achieves better expert partitioning performance. Figure~\ref{fig:conflict_signal} further inspects the pairwise conflict matrices on a 17-motion subset, comparing motion-encoder similarity, our few-step conflict probe, and averaged gradient inner products (\texttt{Mean Grad\_Inner}). Unlike the noisy instantaneous single-step gradients in Table~\ref{table3}, averaging gradient inner products across repeated evaluations suppresses on-policy variance to serve as a diagnostic optimization-interference reference. Encoder similarity exhibits weak alignment with both optimization-based signals (correlations $0.173$ and $0.231$), explaining its limited gains in Table~\ref{table2}, whereas the conflict probe closely matches the averaged gradient-interference structure (correlation $0.739$).

Figure~\ref{tree-exp-3}(b) studies the probing horizon. Short probes are sensitive to optimization noise, whereas long probes deviate from the current expert. A moderate horizon achieves a better trade-off between signal reliability and adaptation locality. 
Although the probe introduces additional computation compared with instantaneous signals, the overhead remains manageable in our setting: it accounts for 37.7\% of additional teacher construction cost, with a full computational cost breakdown provided in Appendix~\ref{app:computational_cost}.

\begin{figure}[!b]
    \centering
    \includegraphics[width=0.98\linewidth]{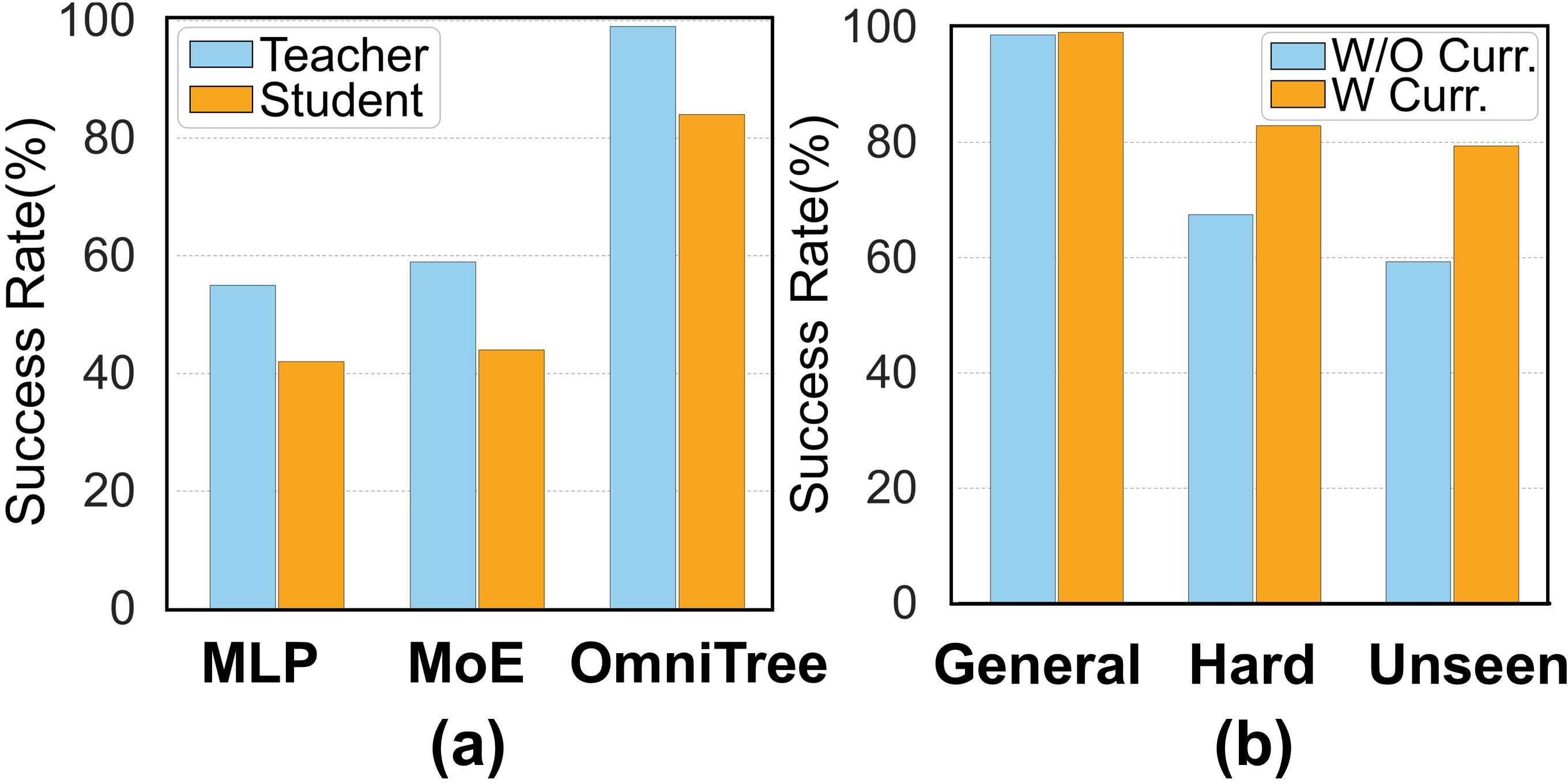}
    \caption{Effectiveness of tree-guided student learning.
(a) Stronger experts yield stronger student policies.
(b) Root-to-leaf curriculum outperforms uniform sampling on challenging motions while preserving general performance.}
    \label{tree-exp-1}
\end{figure}

\subsubsection{Tree-Guided Student Learning (Q5)}
Figure~\ref{tree-exp-1}(a) shows that stronger conflict-driven teachers yield stronger unified students, with OmniTree outperforming MLP and MoE teachers. However, strong teachers alone do not guarantee effective compression: Figure~\ref{tree-exp-1}(b) shows that our root-to-leaf curriculum preserves general tracking while substantially improving hard and unseen transfer by learning shared behaviors before specialized skills.

\subsubsection{Real-world Deployment (Q6)}
We deploy the unified OmniTree student on the Unitree G1 humanoid. As shown in Figure~\ref{tree-exp-5}, a single policy executes diverse challenging whole-body motions, including basketball, taekwondo, and volleyball, demonstrating reliable sim-to-real transfer. Real-world deployment details are provided in Appendix~\ref{app:deployment}.

\section{Conclusion}

In this paper, we identify cross-motion optimization conflict as a key bottleneck in unified humanoid motion tracking and propose OmniTree, a conflict-driven teacher--student framework that recursively partitions conflicting motions into compatible experts and distills them into a single policy via root-to-leaf curriculum learning. Across over 20,000 motions on the Unitree G1, OmniTree substantially improves tracking on both seen and unseen challenging motions. Despite these gains, probe validation remains limited in scale, and teacher-to-student degradation persists due to the observation mismatch between privileged teachers and the deployable student. Future work will explore scalable conflict estimation and stronger distillation to further narrow this gap.

\section*{Acknowledgments}
This work was supported in part by the National Natural Science Foundation of China (62676040, 62506211) and in part by the Guangdong Basic and Applied Basic Research Foundation (2024A1515110065).

\bibliography{aaai2027}

\clearpage
\appendix
\setcounter{secnumdepth}{2}
\renewcommand{\thesection}{\Alph{section}}
\renewcommand{\thesubsection}{\Alph{section}.\arabic{subsection}}
\setcounter{table}{0}
\renewcommand{\thetable}{A\arabic{table}}
\setcounter{figure}{0}
\renewcommand{\thefigure}{A\arabic{figure}}
\setcounter{equation}{0}
\renewcommand{\theequation}{A\arabic{equation}}
\renewcommand{\arraystretch}{0.94}

\twocolumn[
\begin{center}
    {\LARGE\bfseries Appendix\par}
\end{center}
\vspace{1.0em}
]

\section{Data Preprocessing Pipeline}
\label{app:data_preprocessing}

We construct motion data through a preprocessing pipeline that converts raw video
and motion sources into robot-compatible reference trajectories. The pipeline
consists of video segmentation, human motion recovery, robot retargeting,
physics-based refinement, and quality filtering.
\paragraph{Video segmentation.}
For in-the-wild videos, we first perform scene-level and action-level
segmentation. Scene segmentation removes long videos containing multiple camera
shots by detecting visual discontinuities, while action segmentation extracts
continuous human-motion clips using human detection and tracking. The dominant
tracked person is selected and unreliable segments caused by tracking loss,
abrupt spatial jumps, or insufficient duration are removed.

\paragraph{Human motion recovery.}
Each segmented clip is processed by GVHMR to recover global human motion. GVHMR
estimates SMPL-X body parameters and global trajectories from video observations.
For static-camera videos, we use the static-camera configuration; otherwise,
camera motion estimation is enabled to recover global motion trajectories.

\paragraph{Robot retargeting and filtering.}
The recovered SMPL-X motions are converted into Unitree G1 trajectories using
General Motion Retargeting (GMR), which maps human-body motion to robot joint
configurations while preserving the global motion structure. We then apply PHC-based physics
filtering and refinement to remove physically implausible motions. Additional
post-processing corrects ground height, improves foot-ground consistency, and
reduces penetration or floating artifacts.

\paragraph{Quality filtering.}
Finally, we remove clips with invalid values, insufficient duration,
inverse-kinematics failures, severe joint discontinuities, or abnormal kinematic
statistics. The remaining motions are converted into the training format used by
our motion-tracking framework. This preprocessing is applied consistently to both
collected motion sources and in-the-wild motion data.

\section{Implementation Details}
\label{app:implementation}

This section provides additional implementation details for the motion-tracking
environment, policy architectures, reward design, optimization,
simulation, and deployment. 
Unless otherwise specified, all policies are trained
for the Unitree G1 29-DoF humanoid. 

\subsection{Motion Tracking Environment}
\label{app:motion_tracking}

\paragraph{Task formulation.}
Given a retargeted reference motion clip
$m=\{q^{\mathrm{ref}}_t,x^{\mathrm{ref}}_t\}_{t=1}^{T}$, the policy controls the
29 actuated joints of the humanoid to track the reference trajectory. The policy
runs at 50 Hz. The simulator runs at 200 Hz, so each action is held for four
simulation steps. The action $a_t\in\mathbb{R}^{29}$ is interpreted as a desired
joint-position command and converted into torques by a low-level PD controller
with joint-specific scaling and default offsets. Each episode lasts at most 10 s
and terminates early when the robot substantially deviates from the reference.

\paragraph{Motion data and splits.}
All reference motions are retargeted to the Unitree G1 morphology before training.
Tree construction uses only the training split. Held-out motions are reserved for
generalization evaluation and are not used for conflict probing, clustering,
expert fine-tuning, or student distillation. The training collection contains
general locomotion and whole-body motion clips as well as challenging clips used
for hard-motion discovery.

\subsection{Observation Space}
\label{app:observations}

\begin{table}[t]
\centering
\footnotesize
\begin{tabular}{lll}
\toprule
\textbf{Observation} & \textbf{Temporal form} & \textbf{Access} \\
\midrule
Reference joints & Now + 8 future & Reference \\
Global anchor offset & Current & Reference \\
Root velocity & Current & Training-only \\
Body-link kinematics & Current & Training-only \\
Joint positions & Current & Proprioception \\
Joint velocities & Current & Proprioception \\
Previous action & One step & Proprioception \\
Key-body contacts & Current & Training-only \\
\bottomrule
\end{tabular}
\caption{Teacher and expert observation terms.}
\label{tab:teacher_obs}
\end{table}

\begin{table}[b]
\centering
\footnotesize
\begin{tabular}{lll}
\toprule
\textbf{Observation} & \textbf{Temporal form} & \textbf{Noise} \\
\midrule
Reference joints & History & $[-0.05,0.05]$ \\
Future reference & 8 frames & None \\
Projected gravity & History & $[-0.1,0.1]$ \\
Root angular velocity & History & $[-0.2,0.2]$ \\
Joint positions & History & $[-0.01,0.01]$ \\
Joint velocities & History & $[-0.5,0.5]$ \\
Previous action & History & None \\
\bottomrule
\end{tabular}
\caption{Student observation terms. Noise ranges denote uniform perturbations
used during training.}
\label{tab:student_obs}
\end{table}

\paragraph{Teacher and expert observations.}
The teacher and expert policies are reference-conditioned and use additional
simulator states available during training. The observation contains the current
reference, a short future reference horizon, robot kinematics, joint state,
action history, and contact information. The future reference horizon contains
eight frames at 50 Hz. Table~\ref{tab:teacher_obs} summarizes the teacher and expert observation terms.

\begin{table*}[t]
\centering
\footnotesize
\begin{tabular}{llll}
\toprule
\textbf{Module} & \textbf{Network} & \textbf{Main settings} & \textbf{Activation} \\
\midrule
Teacher/expert actor &
MLP &
$[2048,2048,1024,512,256]$ &
SiLU \\
Teacher/expert critic &
MLP &
$[2048,2048,1024,512,256]$ &
SiLU \\
Student actor &
Causal Transformer &
Context 32, dim 320, 12 layers, 8 heads, FFN 1280 &
GeLU \\
Student critic &
MLP &
$[1024,2048,1024,512]$ &
SiLU \\
\bottomrule
\end{tabular}
\caption{Policy and value-function architectures.}
\label{tab:architectures}
\end{table*}

\begin{table*}[t]
\centering
\footnotesize
\begin{tabular}{llll}
\toprule
\textbf{Term} & \textbf{Weight} & \textbf{Target} & \textbf{Scale / penalty} \\
\midrule
Root horizontal position & 1.0 & $p^{xy}_{\mathrm{root}}$ & $\sigma=0.2$ m \\
Root vertical position & 1.0 & $p^z_{\mathrm{root}}$ & $\sigma=0.1$ m \\
Root orientation & 1.0 & $R_{\mathrm{root}}$ & $\sigma=0.3$ rad \\
Root linear velocity & 1.0 & $v_{\mathrm{root}}$ & $\sigma=1.0$ m/s \\
Root angular velocity & 1.0 & $\omega_{\mathrm{root}}$ & $\sigma=3.14$ rad/s \\
Key-body position & 1.0 & $p^{\mathrm{rel}}_{\mathrm{key}}$ & $\sigma=0.10$ m \\
Key-body orientation & 1.0 & $R^{\mathrm{rel}}_{\mathrm{key}}$ & $\sigma=0.3$ rad \\
Key-body linear velocity & 1.0 & $v^{\mathrm{rel}}_{\mathrm{key}}$ & $\sigma=1.0$ m/s \\
Key-body angular velocity & 0.2 & $\omega^{\mathrm{rel}}_{\mathrm{key}}$ & $\sigma=3.14$ rad/s \\
Action rate & -0.1 & $a_t-a_{t-1}$ & Squared norm \\
Joint-limit violation & -10.0 & Joint bound excess & Linear excess \\
Undesired contacts & -0.1 & Non-foot contacts & Force threshold 1.0 \\
\bottomrule
\end{tabular}
\caption{Reward terms used for PPO motion-tracking optimization. Long
mathematical expressions are moved to the text for readability.}
\label{tab:reward_terms}
\end{table*}

\paragraph{Student observations.}
The deployable student uses deployment-consistent observations. It receives a
causal history of proprioceptive signals together with the same reference-motion
interface used by the teacher. It does not observe training-only full-body
simulator state, contact forces, or global linear velocity. The student context
length is 32 policy steps, and the future reference horizon contains eight
frames. The student observation noise used during training is summarized in
Table~\ref{tab:student_obs}.

\subsection{Policy Architectures}
\label{app:architectures}

The root teacher and all tree experts use the same MLP actor-critic architecture.
The deployable student uses a causal Transformer actor for distillation, followed
by a residual MLP and critic during residual reinforcement learning. Table~\ref{tab:architectures} summarizes the architectural settings. The student actor
parameter count is not inferred from this table, since the exact total also
depends on input projections, output heads, and implementation-specific
normalization modules. The expert tree is used only during offline teacher
construction and is not evaluated as a multi-expert ensemble at deployment time.

\subsection{Reward Design}
\label{app:reward}

The teacher and expert policies are trained with a weighted sum of
motion-tracking rewards and regularizers:
\begin{equation}
r_t=\sum_{\ell} w_{\ell} r_{\ell,t}.
\end{equation}
Tracking terms use exponential kernels over squared tracking errors. For a
tracking target $y$ and reference $\hat y$, the generic form is
\begin{equation}
r(y,\hat y;\sigma)=
\exp\left(-\|y-\hat y\|_2^2/\sigma^2\right).
\end{equation}
Orientation tracking uses the corresponding rotation-error vector. Regularizers
penalize excessive action changes, joint-limit violations, and undesired
contacts. Table~\ref{tab:reward_terms} reports only the compact configuration;
the definitions above specify the shared functional form.

\begin{table*}[t]
\centering
\begin{minipage}[t]{0.44\linewidth}
\vspace{0pt}
\centering
\footnotesize
\begin{tabular}{ll}
\toprule
\textbf{Hyperparameter} & \textbf{Value} \\
\midrule
Parallel environments & 4096 \\
Steps per environment & 32 \\
PPO epochs & 3 \\
Mini-batches & 4 \\
Optimizer & AdamW \\
Actor learning rate & $3.0\times10^{-5}$ \\
Critic learning rate & $5.0\times10^{-4}$ \\
Clip parameter & 0.2 \\
Entropy coefficient & 0.005 \\
Value loss coefficient & 1.0 \\
Discount factor $\gamma$ & 0.99 \\
GAE $\lambda$ & 0.95 \\
Target KL & 0.01 \\
Maximum gradient norm & 1.0 \\
Observation normalization & Enabled \\
Advantage normalization & Global \\
\bottomrule
\end{tabular}
\caption{PPO hyperparameters for root-teacher and expert training.}
\label{tab:ppo_hparams}
\end{minipage}\hfill
\begin{minipage}[t]{0.52\linewidth}
\vspace{0pt}
\centering
\footnotesize
\setlength{\tabcolsep}{4pt}
\begin{tabular}{lll}
\toprule
\textbf{Quantity} & \textbf{Mode} & \textbf{Range} \\
\midrule
Joint default-position bias & Startup & $[-0.03,0.03]$ rad \\
Torso center of mass, $x$ & Startup & $[-0.05,0.05]$ m \\
Torso center of mass, $y,z$ & Startup & $[-0.08,0.08]$ m \\
Static friction & Startup & $[0.2,2.0]$ \\
Dynamic friction & Startup & $[0.2,1.5]$ \\
Restitution & Startup & $[0.0,0.7]$ \\
External push interval & Interval & $[0.5,2.0]$ s \\
Push linear velocity, $x,y$ & Interval & $[-1.0,1.0]$ m/s \\
Push linear velocity, $z$ & Interval & $[-0.3,0.3]$ m/s \\
Push angular velocity, roll/pitch & Interval & $[-0.8,0.8]$ rad/s \\
Push angular velocity, yaw & Interval & $[-1.2,1.2]$ rad/s \\
\bottomrule
\end{tabular}
\caption{Domain-randomization ranges. All intervals denote uniform sampling.}
\label{tab:domain_rand}
\end{minipage}
\end{table*}

\begin{figure*}[t]
    \centering
    \includegraphics[width=1\linewidth]{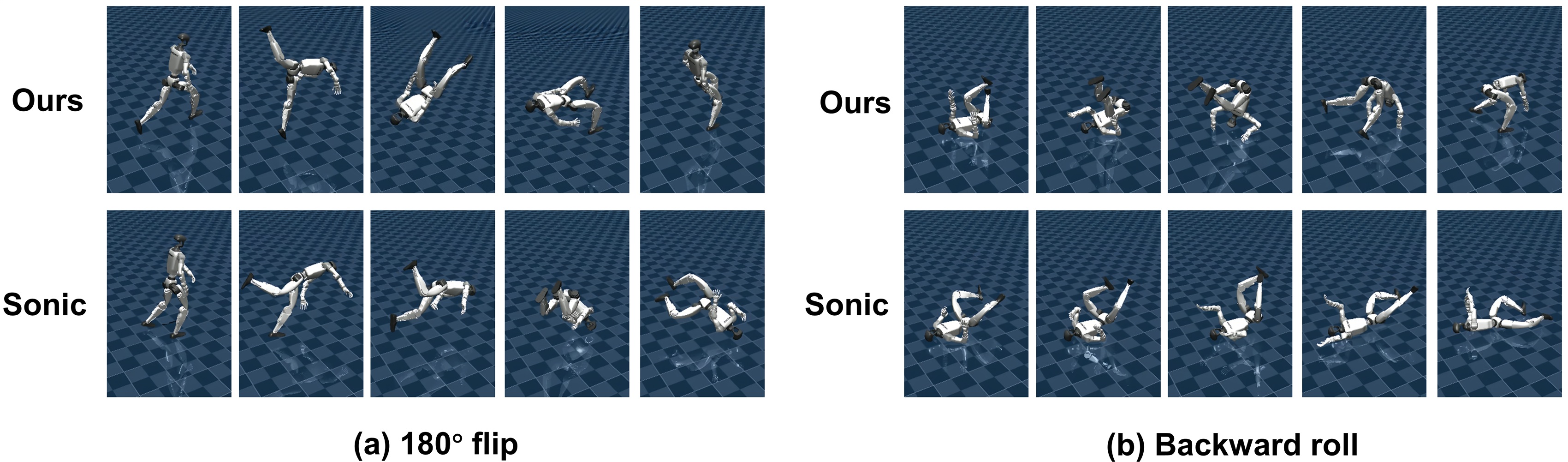}
    \caption{Qualitative comparison on highly dynamic motions.
Cross-motion optimization conflicts can drive jointly optimized policies toward
compromised solutions that fail to preserve sufficient take-off impulse, ground
reaction force, or angular momentum for extreme motions such as flips and
backward rolls. OmniTree better maintains these motion-specific dynamics for
successful tracking.}
\label{fig:conflict_failure}
\end{figure*}

\subsection{PPO Training}
\label{app:ppo}

The root teacher is optimized with on-policy PPO. The checkpoint used to
construct the expert tree is selected after 25,000 PPO iterations. All child
experts are initialized from their parent checkpoints and fine-tuned with the same
PPO objective, environment, action space, and reward. Unless otherwise specified,
expert fine-tuning uses uniform sampling over the expert-specific motion subset
and disables the motion curriculum so that specialization is determined by the
assigned motions rather than by a changing sampling schedule. The PPO hyperparameters are listed in Table~\ref{tab:ppo_hparams}.

\subsection{Domain Randomization}
\label{app:domain_randomization}

For robustness experiments and real-world deployment, physical parameters are
randomized at episode initialization and external disturbances are injected during
rollout. The full randomization preset is summarized in
Table~\ref{tab:domain_rand}.

\subsection{Simulator Details}
\label{app:simulator}

All reinforcement learning training and Isaac Lab evaluation are performed in
Isaac Lab / Isaac Sim with GPU PhysX. The Unitree G1 model contains 29 actuated
degrees of freedom. Contact sensors are attached to key bodies for teacher
observations and contact-related reward terms. 

\subsection{Deployment Details}
\label{app:deployment}

The deployed controller uses the unified student policy, which is exported to ONNX and executed by
a ROS2-based control interface on the Unitree G1 humanoid. At runtime, the policy
receives reference-motion inputs and proprioceptive state, then outputs desired
joint-position targets for the low-level robot controller.

\section{Qualitative Experiment}
\label{app:dynamic_motion}

Highly dynamic motions are sensitive to small errors in early-stage dynamics.
When heterogeneous motions are jointly optimized, cross-motion conflicts can
drive policies toward compromised solutions that fail to preserve the take-off
impulse, ground reaction force, or angular momentum required by extreme
behaviors. These missing dynamic
components can turn small tracking errors into complete failures.
Figure~\ref{fig:conflict_failure} provides qualitative comparisons on such
challenging motions and demonstrates the benefit of conflict-driven
specialization.

\section{Expert Tree Construction}
\label{app:tree_construction}

\begin{table*}[t]
\centering
\begin{minipage}[t]{0.48\linewidth}
\vspace{0pt}
\centering
\footnotesize
\begin{tabular}{ll}
\toprule
\textbf{Hyperparameter} & \textbf{Value} \\
\midrule
Probe initialization & Parent checkpoint \\
Probe updates & 50 \\
Actor learning rate & $3.0\times10^{-5}$ \\
Critic learning rate & $5.0\times10^{-4}$ \\
Target rollouts per motion & 8 windows \\
Rollout length & 256 policy steps \\
PPO buffer batch size & 8192 \\
Tie-breaker & Lower cooperation-cut ratio \\
\bottomrule
\end{tabular}
\caption{Implementation hyperparameters for conflict probing and cluster
selection.}
\label{tab:probe_hparams}
\end{minipage}\hfill
\begin{minipage}[t]{0.48\linewidth}
\vspace{0pt}
\centering
\footnotesize
\begin{tabular}{ll}
\toprule
\textbf{Setting} & \textbf{Value} \\
\midrule
Teacher supervision & Routed tree teacher \\
Loss & Smooth-L1 action matching \\
Precision & BF16 mixed precision \\
Optimizer & AdamW \\
Learning rate & $1.0\times10^{-4}$ \\
Mini-batches & 128 \\
Gradient accumulation & 2 \\
Parallel environments & 4096 \\
Student context & 32 policy steps \\
Future reference horizon & 8 frames \\
\bottomrule
\end{tabular}
\caption{Student distillation configuration.}
\label{tab:student_distill}
\end{minipage}
\end{table*}

\begin{table*}[t]
\centering
\begin{minipage}[t]{0.46\linewidth}
\vspace{0pt}
\centering
\footnotesize
\begin{tabular}{lc}
\toprule
\textbf{Component} & \textbf{GPU-hours} \\
\midrule
Root teacher training & 346 \\
Conflict probing & 245 \\
Expert fine-tuning & 405 \\
\midrule
Additional teacher construction & 650 \\
Total including root teacher & 996 \\
\bottomrule
\end{tabular}
\caption{Overall computation cost of OmniTree teacher construction. The conflict
probe ratio is computed over the additional construction cost after root
initialization, i.e., $245/(245+405)=37.7\%$.}
\label{tab:compute_overall}
\end{minipage}\hfill
\begin{minipage}[t]{0.50\linewidth}
\vspace{0pt}
\centering
\footnotesize
\begin{tabular}{lcc}
\toprule
\textbf{Stage}  &
\textbf{Experts} &
\textbf{GPU-hours} \\
\midrule
Layer 1 probe &  -- & 205 \\
Layer 1 fine-tuning &  12 & 125 \\
Layer 2 probe &  -- & 30 \\
Layer 2 fine-tuning &  18 & 115 \\
Layer 3 probe &  -- & 6 \\
Layer 3 fine-tuning &  14 & 100 \\
Layer 4 probe &  -- & 4 \\
Layer 4 fine-tuning &  7 & 65 \\
\bottomrule
\end{tabular}
\caption{Layer-wise computation cost of conflict probing and fine-tuning. The reported values are rounded GPU-hours. Layers denote non-root levels; the root expert is not counted as a layer.}
\label{tab:compute_layers}
\end{minipage}
\end{table*}

\subsection{Construction Scope}
\label{app:tree_scope}

Tree construction starts from the root-teacher checkpoint selected at 25,000 PPO
iterations. Although the curated Hard Set contains 3,987 clips, the hard-motion
universe for expert construction is obtained by applying hard mining to training
motions from both the General Set and the Hard Set. This procedure identifies
3,453 residual hard motions. A motion is included if it fails the root-teacher
success criterion, has global MPJPE above 400 mm, or has local MPJPE above
90 mm. Motions outside this hard-motion universe are not recursively split and
remain assigned to the root teacher.

\subsection{Probe and Clustering Hyperparameters}
\label{app:probe_hparams_section}

The conflict probe uses the same PPO actor surrogate as expert training, but with
a short adaptation horizon. Optimizer state is not loaded from the parent during
probing, so the measured response reflects the parent checkpoint and the probed
motion rather than accumulated optimizer history. During the target-loss pass,
the parent and adapted policies are evaluated on the same rollout buffer for each
target motion. Table~\ref{tab:probe_hparams} summarizes the probing and clustering hyperparameters.

\subsection{Child Expert Fine-Tuning}
\label{app:child_training}

After a split, each child expert is initialized from its parent and fine-tuned
only on its assigned cluster. The fine-tuning setup keeps the reward, action
space, observation space, and PPO hyperparameters (Table~\ref{tab:ppo_hparams}) unchanged. Motion sampling is uniform
within the child subset, and the motion curriculum is disabled so that each child
optimizes exactly the assigned partition.

\subsection{Tree Topology}
\label{app:tree_stats}

The final expert tree contains four non-root specialization levels and one root
expert. In total, the tree has 52 expert nodes---one root expert and 51 non-root experts across Layers 1--4 (Table~\ref{tab:compute_layers}). After
distillation, inference uses only the single student policy.

\subsection{Student Distillation}
\label{app:student}

After tree construction, the routed tree teacher is distilled into a single
student policy. For each rollout sample, the teacher action is provided by the
expert assigned to the corresponding reference motion. Motions that are not routed
to specialized experts are supervised by the root teacher. The student is trained
with a Smooth-L1 imitation loss:
\begin{equation}
\mathcal{L}_{\mathrm{BC}}
=\mathrm{SmoothL1}\left(\pi_{\phi}(\mathbf{h}_t,\mathbf{g}_t), \mathbf{a}^{\mathrm{teacher}}_t\right),
\end{equation}
where $\mathbf{h}_t$ denotes the causal student observation history and $\mathbf{g}_t$ denotes the
future reference target (folded into $\mathbf{h}_t$ in the main text for brevity). The same distillation configuration is used for all
student baselines; only the teacher supervision source differs. The distillation hyperparameters are listed in Table~\ref{tab:student_distill}.

\paragraph{Curriculum sampling.}
The student is trained with a root-to-leaf curriculum. Training starts with a
higher sampling probability for motions supervised by the root teacher and
gradually increases the relative frequency of hard motions supervised by deeper
experts. During student distillation, the simple-motion sampling ratio is
annealed from 0.9 to 0.5, with the remainder assigned to hard motions.

\paragraph{Residual reinforcement learning.}
For deployment-oriented refinement, the frozen distilled policy is augmented
with a residual policy:
\begin{equation}
\mathbf{a}_t=\pi_{\mathrm{BC}}(\mathbf{h}_t,\mathbf{g}_t)+\Delta\pi_{\psi}(\mathbf{h}_t,\mathbf{g}_t).
\end{equation}
The residual policy is optimized with reinforcement learning under domain
randomization. This stage improves robustness while preserving the distilled
behavior prior.

\section{Computational Cost}
\label{app:computational_cost}

OmniTree introduces additional computation during offline teacher construction,
including conflict probing and expert specialization. After distillation, the
expert tree is discarded and only the single student policy is used for
deployment. All computation costs are measured on NVIDIA L20 GPUs.

Table~\ref{tab:compute_overall} summarizes the overall computation cost. The
conflict probe accounts for 37.7\% of the additional teacher construction cost
after root initialization.
Table~\ref{tab:compute_layers} reports the expert count and computation cost for
each recursive construction layer. After the first layer, probing and fine-tuning
are applied only to the remaining residual hard subsets, whose exact sizes depend
on the preceding specialization results.

\end{document}